\documentclass{wseas}
\usepackage{amsmath}
\usepackage{booktabs}
\usepackage{etoolbox}
\usepackage{microtype}
\usepackage{tikz}
\usetikzlibrary{arrows.meta,positioning}
\hypersetup{hidelinks,plainpages=false,hypertexnames=false,pdftitle={Conditioning on Control: A Latent World Model for Cross-Plant Anomaly Detection}}
\newcommand{\norm}[1]{\left\lVert #1\right\rVert}

\newcommand{\swt}{\textsc{SWaT}}
\newcommand{\wadi}{\textsc{WaDi}}
\AddToHook{env/thebibliography/begin}{\small}
\patchcmd{\thebibliography}{\sloppy}{\setlength{\itemsep}{2pt}\sloppy}{}{}

\title{Conditioning on Control: A Latent World Model for Cross-Plant Anomaly Detection}
\author{LUYAO WANG \\
University of Malaya, Malaysia}

\begin{document}
\twocolumn[
  \begin{@twocolumnfalse}
    \maketitle
    \begin{abstract}
    A change in water level or flow can be a routine response to a controller action. Its significance for monitoring depends on what the plant was doing and how it should have responded. This paper proposes a latent world model for transferring such expectations between industrial plants that share a measurable process loop. The model learns multi-step sensor predictions conditioned on recorded actuation. It uses medoids of normal operating histories to identify regimes, matches source and target regimes through their observed sensor responses, and uses the matched source dynamics as a prior for fitting target dynamics. A calibrated forecast-surprise score converts discrepancies into alarms. In a scalar transition model, we derive when a transferred prior reduces estimation error and when it causes negative transfer. We specify a bidirectional evaluation on the Secure Water Treatment and Water Distribution testbeds to distinguish the contributions of action conditioning, multi-step prediction, and regime matching. The protocol uses normal data for fitting and calibration and reserves event annotations for evaluation.
    \end{abstract}
  \end{@twocolumnfalse}
  \vspace{2ex}
]

\section{Introduction}

A pump starts and a tank level rises. Either the same rise with the pump idle or the absence of a rise after the pump starts can merit attention. A detector that scores a single reading or a window embedding can learn correlations between actuation and sensor values. A predictive detector poses a more specific question: given the recent state and the actuation recorded since then, is the current reading consistent with the normal response? This question matters when a model moves between plants whose sensors have different ranges and whose controllers spend different amounts of time in each operating regime. Industrial control research has documented such difficulties in reusing data and models across environments~\cite{umer2022mlics,kravchik2018icscnn}.

Consider two plants that both regulate liquid level using a pump. Measurements from their fill phases can occupy different regions in raw feature space because the vessels have different capacities. Conversely, similar level histories can precede different responses when one controller is preparing to fill and the other is preparing to drain. Aligning the distributions of histories alone removes neither ambiguity. We study a restricted but testable alternative: align normal regimes by how their sensors evolve under the same logged actuator patterns, and transfer only where this correspondence is supported by normal data.

We represent the plant with a recurrent latent state and a transition driven by recorded actuation. The state can be rolled forward over several intervals and decoded into predictive distributions over the monitored sensors. Each target regime has a local transition adapter. The adapter starts from a matched source prior when normal episodes support a match, and it can adapt to the target using normal telemetry. At monitoring time, the model compares the sensor measurements with earlier forecasts, then updates its state with the newly observed measurements. An unexpected response can thus be scored even when every individual measurement sits inside its normal range.

We formulate cross-plant monitoring as action-conditioned prediction for semantically matched process loops. Response-based medoid matching proposes a source prior for each local target transition, with a fallback for unsupported regimes. A scalar analysis characterizes how the quality of that prior affects estimation risk. We also specify a bidirectional evaluation that uses a common alarm policy and controls for source pretraining, local model capacity, and access to actuation.

\begin{figure*}[t]
\centering
\begin{tikzpicture}[
   node distance=3.0mm and 7.3mm,
   every node/.style={font=\small},
   cell/.style={draw=black!48,rounded corners=2pt,align=center,
      minimum height=11mm,text width=34mm,inner sep=2pt},
   source/.style={cell,fill=blue!5},
   monitor/.style={cell,fill=teal!6},
   guide/.style={font=\small\bfseries,anchor=west},
   arrow/.style={-{Stealth[length=2mm]},thick,draw=black!60}
]
\node[source] (logs) {Normal source and target logs};
\node[source,right=of logs] (profiles) {Medoids and normal response profiles};
\node[source,right=of profiles] (match) {Match regimes with shared response support};
\node[source,right=of match] (fit) {Fit target transition adapters};
\node[guide,above=2mm of logs.north west] {Fitting};
\node[monitor,below=10mm of logs] (state) {Earlier sensor history and logged actuation};
\node[monitor,right=of state] (roll) {Roll forward in latent state};
\node[monitor,right=of roll] (score) {Score the newly observed sensors};
\node[monitor,right=of score] (alert) {Apply target alarm threshold};
\node[guide,above=2mm of state.north west] {Monitoring};
\draw[arrow] (logs) -- (profiles);
\draw[arrow] (profiles) -- (match);
\draw[arrow] (match) -- (fit);
\draw[arrow] (state) -- (roll);
\draw[arrow] (roll) -- (score);
\draw[arrow] (score) -- (alert);
\draw[arrow,dashed] (fit.south) -- ++(0,-3.3mm) -| (roll.north);
\end{tikzpicture}
\caption{Regime matches determine which source transitions inform fitting. The fitted world model predicts the target sensor response from past observations and the logged actuation up to the forecast endpoint. The monitor scores new readings before assimilating them.}
\label{fig:overview}
\end{figure*}
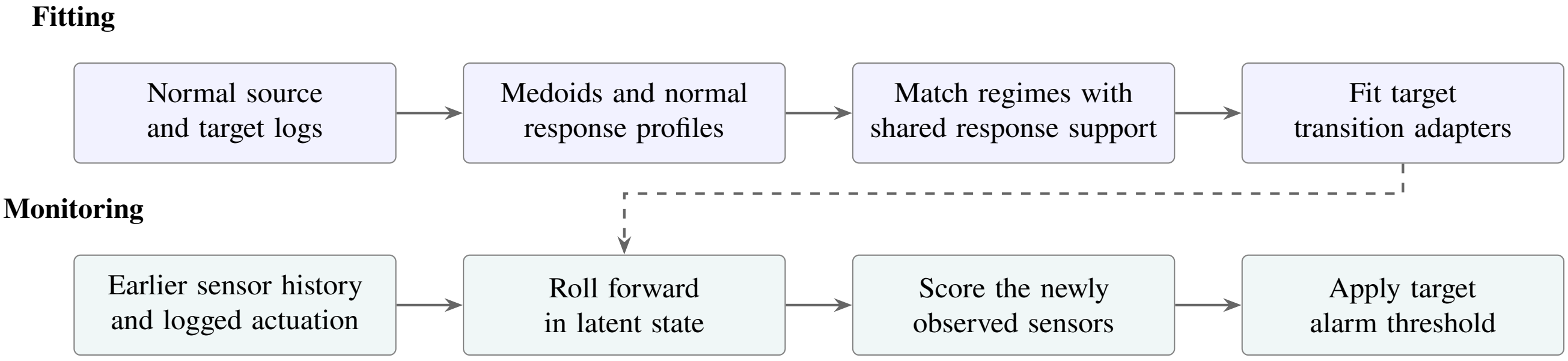

\section{Related Work}
\label{sec:related}

\subsection{Latent World Models}

Recurrent world models learn a compact representation together with dynamics that support simulated trajectories~\cite{ha2018world}. PlaNet uses latent dynamics for planning from images, and Dreamer learns policies through imagined trajectories~\cite{hafner2019planet,hafner2025dreamer}. These works use prediction to evaluate actions in a learned environment. In our setting, the controller supplies the actions, and the monitor evaluates the plausibility of the resulting sensor trajectory. The rollout is conditional on the observed actuation sequence. Closed-loop logs alone generally cannot identify the effect of replacing that sequence by an intervention.

Physiological modeling illustrates another use of temporal simulation. Organ-Agents models interactions among physiological subsystems, and work on sepsis early warning uses simulated physiological trajectories to support temporal interpretation~\cite{chang2025organagentsverified,nie2026sepsis}. Our setting conditions the forecast on recorded industrial actuation and evaluates discrepancies at the level of measured process variables.

\subsection{Process Monitoring and Cross-Domain Transfer}

Prediction errors are already used for process monitoring. Kravchik and Shabtai use convolutional forecasting to compare expected and observed behavior in a water-treatment testbed~\cite{kravchik2018icscnn}. GDN predicts multivariate time series with learned sensor relationships, while TranAD uses attention-based encoders for anomaly detection~\cite{deng2021gdn,tuli2022tranad}. The question here is whether normal action-conditioned dynamics can be reused across plants after accounting for a change in process regime.

Domain-adversarial training learns representations that are hard to distinguish by domain~\cite{ganin2016dann}. PRACTISED aligns recurring patterns in cross-domain time series and includes transfer from \swt{} to \wadi{}~\cite{zhang2025practised}. Almansour et al. study transfer in both directions and compare centroid, multimodal, and local-neighborhood scores computed on window embeddings~\cite{almansour2026crossplant}. In our method medoids index normal histories. Medoid-associated sensor responses select which transition parameters to borrow, and discrepancies on subsequent sensor measurements provide the alarm evidence. This distinction motivates comparisons with both static prototype scoring and a local-density baseline.

\section{Method}

\subsection{Problem Definition and Signal Mapping}
\label{sec:task}

Let \(p\in\{s,r\}\) denote the source or receiving plant. A record contains observed sensors \(x^p_t\in\mathbb{R}^{d}\), a sensor validity mask \(m^p_t\in\{0,1\}^{d}\), and a vector \(u^p_t\) of actuator states available after the sensor sample at \(t\) and before the next sample. The history \(\mathcal H^p_t\) contains the last \(L\) sensor samples and masks through \(t\), together with the preceding actuator samples. We fit models with normal records from both plants. At each target timestamp the monitor reports a score, an alarm decision, or an insufficient-data status. Event labels define the retrospective evaluation only.

The method assumes comparable process loops. A signal map specifies the physical quantity, process role, measurement units, and actuation semantics for each shared slot. A tank-level channel can be mapped to relative operating level using a documented range. Two actuator channels can be matched if they both encode the same role and type of signal, such as a recorded pump state. A requested command and a measured actuator position are treated as different signals. The map uses process documentation and normal fitting records. Required inputs and the map are fixed before evaluation.

The source and target retain separate normalization parameters for sensor slots without a documented operating range. These parameters are median and interquartile range fitted on each plant's normal fitting data, with a lower bound on the scale. For a subset of slots, \(y^p_{t,i}\) denotes the reading in shared physical units or on a scale defined by a documented operating range. Cross-plant response distances use only these slots. Known gaps split sequences into segments. A missing required actuator value invalidates any rollout that crosses it. Optional context sensors enter through masks. The fitting loss and the primary monitoring score use the same prespecified sensor slots. Fitting and monitoring use the same resampling and lag conventions.

\subsection{Action-Conditioned Latent Dynamics}
\label{sec:dynamics}

The encoder \(E_\theta\) summarizes a history in a recurrent state \(z^p_t=E_\theta(\mathcal H^p_t)\). Let \(F_\theta\) be a shared transition, \(D_\theta\) a probabilistic decoder, and \(\phi\) a fixed feature map consisting of the current latent state, the actuator features, and a constant. For a rollout starting at \(t\), we choose a local adapter \(A^p_{k(t)}\) using the history at its origin and keep it fixed for the rollout:
\begin{align}
  \hat z_{t\mid t} &= z^p_t, \notag\\
  v_{j\mid t} &= \phi(\hat z_{j\mid t},u^p_j), \notag\\
  \hat z_{j+1\mid t} &= F_\theta(\hat z_{j\mid t},u^p_j)
                       + A^p_{k(t)}v_{j\mid t}, \label{eq:transition}\\
  (\mu_{j+1\mid t},\sigma_{j+1\mid t})
    &= D_\theta(\hat z_{j+1\mid t}). \notag
\end{align}
The decoder returns one mean and positive standard deviation per sensor. A diagonal Gaussian gives a tractable marginal predictive score. We bound its scale away from zero. The recurrent rollout can model cross-sensor interactions through the shared latent state even though the decoder scores sensor marginals independently. For horizon \(h\) the model uses \(u_t,\ldots,u_{t+h-1}\), without assimilating \(x_{t+1},\ldots,x_{t+h-1}\). Short horizons keep a rollout close to the regime at its origin.

Let \(\mathcal J^p_{t,h}\) be the set of valid monitored channels at \(t+h\) and let \(\mathcal Q\) be the set of horizons. With \(\ell(x;\mu,\sigma)=-\log\mathcal N(x;\mu,\sigma^2)\), the loss for a forecast origin is
\begin{equation}
  L^p_t=\operatorname{avg}_{h\in\mathcal Q}
   \operatorname{avg}_{i\in\mathcal J^p_{t,h}}
   \ell(x^p_{t+h,i};\mu_{t+h\mid t,i},\sigma_{t+h\mid t,i}).
\label{eq:nll}
\end{equation}
The fitting loss omits invalid horizons and averages across the valid monitored slots at each remaining horizon. We first train \(E_\theta,F_\theta,D_\theta\) on source normal data with \(A=0\), and then freeze these modules for adapter fitting. Freezing preserves the latent coordinates under which source and target adapter coefficients are compared. It also limits the model's ability to absorb large plant differences, which the full fine-tuning baseline tests.

\subsection{Response-Based Regime Correspondence}
\label{sec:regime}

For each plant, we cluster normal history descriptors with \(K\)-medoids~\cite{kaufman1990pam}. The descriptor \(g(\mathcal H_t)\) concatenates the final normalized readings, their within-window slopes, and the last observed actuator states and their recent occupancies. We scale descriptor components using normal fitting data within each plant. Medoids are observed histories. A rollout origin is routed to its nearest medoid in its own plant if the required history is available. The routing distance is local to the plant and does not enter the alarm score.

To compare regimes across plants, we form a response profile \(R^p_{k,c}\) for each medoid cluster \(k\) and each predefined actuator pattern \(c\). A pattern records the origin actuator state and either a held state or a single logged transition in a specified interval. Within the associated clean historical windows, the profile is the coordinatewise median of
\[
  \left[\,y^p_{t+h,i}-y^p_{t,i}\,\right]_{h\in\mathcal Q,\ i\in\mathcal I}
\]
in shared units, where \(\mathcal I\) contains the comparable response channels. We count support using nonoverlapping origins for each cell and compare descriptors over only the response coordinates and actuator patterns supported in both plants. Profiles are computed once on fitting data. A future sensor value is therefore used to estimate a normal training profile but never to route or match a test window. The profiles summarize observed responses under closed-loop operation. Differences in starting states and unlogged control inputs can still affect these estimates.

For target regime \(k\) and source regime \(j\), let \(D_{kj}\) be the root mean squared profile difference over their common coordinates, using prespecified per-channel scaling in shared units. We keep a candidate only if its common cells have at least \(n_{\min}\) nonoverlapping origins per plant and the best distance is at most \(\delta\). When several source regimes qualify, we use the smallest \(D_{kj}\), with ties broken by greater shared support. If no eligible regime qualifies, the target retains its own adapter regularization. A single distance cutoff is selected on normal target validation data using forecasting loss. The cutoff can reject every source match.

\subsection{Fitting Local Transition Adapters}

We fit a source adapter \(A^s_j\) for each sufficiently populated source regime by minimizing its average multi-step forecasting loss with a Frobenius penalty toward zero. We then fit a target global adapter \(A^r_0\) on pooled target-normal windows, regularized toward zero. For target regime \(k\), define \(B_k=A^s_{j(k)}\) for an accepted match and \(B_k=A^r_0\) otherwise. Its local fit is
\begin{equation}
\min_A\;
  \frac{1}{N_k}\sum_{t\in C^r_k}L^r_t(A)
  +\lambda\norm{A-B_k}_{\!F}^{2},
\label{eq:adapter}
\end{equation}
where \(C^r_k\) is the set of usable target fitting origins and \(N_k=|C^r_k|\). If a target regime has too few observations to fit a local adapter, it uses \(A^r_0\). At inference, a history outside the normal routing support also uses \(A^r_0\), with the fallback recorded as monitoring metadata. Detection remains defined when the fallback has enough valid inputs. Figure~\ref{fig:overview} shows how matching influences fitting and how the fitted dynamics are used at monitoring time.

This construction makes the transferred object explicit. Source data influence the shrinkage center of a local transition, while target observations determine how far the fitted adapter moves from that center. All target variants have access to the same target-normal fitting windows. Keeping the same backbone, local adapter sizes, medoid partition, and forecast loss permits a direct comparison between matched source centers and target-only centers.

\subsection{Forecast Surprise and Alarm Calibration}
\label{sec:score}

At receiving time \(t\) the monitor evaluates the forecasts issued from origins \(t-h\) for \(h\in\mathcal Q\). Each origin can be rolled forward incrementally as its intervening actuator states become available. Before assimilating \(x_t\), the monitor computes the average negative log likelihood over valid sensor slots for each mature horizon. Sensor values between the origin and endpoint do not enter that rollout. Each forecast conditions on actuator inputs available before the reading it scores. The horizon measures the gap between the last assimilated sensor sample and the scored sample.

Normal validation data give a median and a robust scale for the loss at each horizon. We average their standardized values to produce a score \(S_t\). The primary score requires all selected horizons and a fixed set of valid monitored sensor slots, keeping the score dimension constant. The monitor reports insufficient data during warm-up or after input loss and logs that coverage separately. Positive per-channel standardized contributions provide a ranking of forecast discrepancies for review. The ranking identifies where the observed response departs from its forecast.

We calibrate the alarm on a separate normal target segment. For each fixed-duration block with adequate score coverage, let \(M_b=\max_{t\in b}S_t\). With \(n\) calibration blocks and nominal block alarm probability \(\alpha\), the threshold is the \(\lceil(n+1)(1-\alpha)\rceil\)-th smallest calibration maximum, with \(+\infty\) used if the rank exceeds \(n\). During monitoring a block can emit one alarm, at the first valid threshold crossing. Under joint exchangeability of the normal calibration and next-block maxima, and with the scoring model fixed, the rank rule bounds the probability of a threshold crossing in the next eligible block by \(\alpha\)~\cite{angelopoulos2023conformal}. Industrial streams can retain serial dependence after blocking and change across shifts. We use the rank as a calibration rule and assess realized alarm rates on later normal data~\cite{xu2021timeseries}.

\section{When Does a Source Prior Help?}
\label{sec:analysis}

Consider a scalar coefficient \(\beta\) of a local transition. Suppose the target has an unbiased estimate \(Z\) with variance \(v\), and let \(b\) be a fixed source prior. For a fixed shrinkage weight \(w\in(0,1]\), set \(\hat\beta_b=(1-w)Z+wb\). Squared error separates into the variance of the target estimate and the error introduced by shrinkage:
\begin{equation}
  \mathbb E[(\hat\beta_b-\beta)^2]
       =(1-w)^2v+w^2(b-\beta)^2.
\label{eq:risk}
\end{equation}
Indeed, \(\hat\beta_b-\beta=(1-w)(Z-\beta)+w(b-\beta)\), and the cross term has zero expectation. For a target-only reference center \(b_0\) under the same assumptions, the risk difference equals
\begin{equation}
  w^2\big[(b-\beta)^2-(b_0-\beta)^2\big].
\label{eq:riskdiff}
\end{equation}
Thus a source center improves on a similarly regularized target fit exactly when it lies closer to the target coefficient than the target-only center. Relative to the unregularized estimate \(Z\), the improvement condition is \((b-\beta)^2 < (2/w-1)v\).

The calculation concerns parameter estimation in a fixed scalar regime. In the proposed model, candidates are selected using observed responses, local estimates can be correlated with the selected center, and parameter error need not translate to alarm performance. Whether a close response profile yields a closer source coefficient is an empirical question. The comparisons in Section~\ref{sec:experiments} test whether response matching improves prediction, whether that improvement persists in monitoring, and how both change with target fitting data.

\section{Experiments}
\label{sec:experiments}

\subsection{Testbeds and Chronological Split}

The protocol uses the iTrust Secure Water Treatment (\swt) and Water Distribution (\wadi) testbeds~\cite{mathur2016swat,ahmed2017wadi}. We specify the \swt.A1 and December 2019 \wadi.A2 historian releases~\cite{itrustswat,itrustwadi}. Record the exact filenames, sampling cadence, release revisions, and gaps before constructing windows. The protocol considers both \swt{} to \wadi{} and \wadi{} to \swt{}. Each direction uses a role-matched shared loop, such as a level-control loop with comparable recorded actuator and level measurements, if supported by the normal fitting records. The signal map and the list of admissible loops are fixed before inspecting test labels. If the required signal semantics or timing cannot be reconciled, that pair is ineligible for the specified analysis. Reported coverage is restricted to the eligible signals and test periods.

In each direction source pretraining and checkpoint selection use chronologically disjoint segments of the normal source release. The target uses a prespecified normal adaptation segment, a disjoint normal validation segment for model and scale selection, and a separate normal calibration segment for the alarm threshold. The evaluation uses later normal periods and the event release, retaining its native timestamps and labels. Within the normal target release, use the initial adaptation budget, then eight hours of validation and twenty-four hours of calibration at fixed timestamps shared by every budget. Assign the remaining later normal period to the false-alarm evaluation. Use a boundary guard of at least \(L+\max\mathcal Q\) samples so no model window can span split boundaries. Timestamp gaps and maintenance intervals marked by the release are handled using the same fixed rules for every method.

The planned adaptation budgets are 30 minutes, two hours, and eight hours of normal target records. Validation and calibration times are additional target data and are held constant across these conditions. The candidate starting configuration is one-second sampling where supported by both releases, a 60-second history, a 64-dimensional latent state, horizons of 1, 5, and 15 seconds, and a one-layer GRU encoder. The transition uses a GRU cell driven by the current actuator features, and the decoder uses a two-layer MLP with a 64-unit hidden layer and separate mean and scale heads. Fit with AdamW and early stopping on normal validation loss. Use candidate regime counts \(K\in\{2,4,8\}\), select regularization on a logarithmic grid, and determine response cells from at least five disjoint origins per plant. Hyperparameter ranges, seed count, coverage rules, and allowable timing offsets must be fixed in a run manifest before test evaluation.

\subsection{Comparisons and Mechanism Tests}

First compare with persistence, an actuator-conditioned linear autoregression, GDN, and TranAD. Each model sees only the shared mapped inputs and the same permitted normal data. Compare static distance to normal target medoids and nearest-neighbor distance using the same history descriptors. These controls distinguish the value of temporal forecasting from a score based on proximity to normal histories. If PRACTISED can be reproduced under the same supervision and split, include it as a cross-domain comparator and document any protocol changes. Report each method with its own normal-only calibration threshold under the common block alarm policy.

To isolate transfer, compare the proposed method with the same model trained from scratch on target normal data, the frozen source model without local adaptation, global target fine-tuning, and local target-only shrinkage toward \(A^r_0\). For the central comparison, keep the same pretraining, target partition, and number of parameters while replacing response-selected source adapters by (i) target-only centers, (ii) an equally sized history-only matching rule using the shared response slots, and (iii) randomly assigned eligible source centers. In the third comparison, preserve the number of accepted target matches. This controls for changing the fraction of target origins regularized toward a source.

Compare two globally adapted world models of the same size, with a recorded actuator input in one and a fixed null input in the other. Both models use a single global adapter, so history routing cannot pass actuator information to the actuator-free variant. Separately train a one-step variant of the proposed model with the same maximum history. Evaluate the contribution of actuation through the change in forecast loss on held-out normal segments containing legitimate state changes. Report the same loss on steady-state segments to quantify where the difference occurs. Compare forecast losses separately by horizon on a common eligible timestamp set. Evaluate the one-step model's detection score at one step and the multi-step model both at one step and using all three horizons so the effect of rollout training can be distinguished from combining multiple scores.

\begin{table*}[t]
\centering
\small
\setlength{\tabcolsep}{6pt}
\caption{Bidirectional transfer between simulated tanks A and B.
The target fitting budget is two hours, with separate normal
validation and calibration. Results are averaged over five seeds
per direction. AP is pointwise average precision.}
\label{tab:sim_results}
\begin{tabular}{@{}lcccccc@{}}
\toprule
& \multicolumn{3}{c}{Tank \(A \to B\)}
& \multicolumn{3}{c}{Tank \(B \to A\)} \\
\cmidrule(lr){2-4}\cmidrule(l){5-7}
Method & AP & Event recall & False alarms/h
       & AP & Event recall & False alarms/h \\
\midrule
Target-only global               & 0.527 & 0.539 & 0.200 & 0.528 & 0.533 & 0.317 \\
Source-prior global              & 0.514 & 0.544 & 0.334 & 0.521 & 0.517 & 0.301 \\
Target-prior local               & 0.509 & 0.567 & 0.251 & 0.524 & 0.522 & 0.284 \\
Response-matched local with gate & 0.509 & 0.567 & 0.251 & 0.524 & 0.522 & 0.284 \\
\bottomrule
\end{tabular}
\end{table*}

\subsection{Metrics and Interpretation}

Use pointwise area under the precision--recall curve (AUPRC) for ranking, computed on the same evaluable timestamps across models, and report score coverage on the entire stream. Avoid point adjustment, which credits an entire anomalous interval when a model detects any one point within it~\cite{kim2022rigorous}. At the calibrated operating point, count a labeled event as detected if an alarm is emitted within its annotated interval. Use all retained labeled events for the primary denominator and report event coverage separately. Measure delay to the first in-event alarm and report the number of missed events alongside its distribution. Report false alarms per hour of eligible held-out normal time and the fraction of all normal time monitored. Use ten-minute blocks and a nominal block alarm probability of 0.05 for the main operating point. Block boundaries are fixed by the data split before test labels are accessed.

Table~\ref{tab:results} specifies the main comparison by direction. Report the other budgets separately, summarize uncertainty using paired contiguous-block resampling for timestamp measures, and report event counts with event-level uncertainty when the number of events permits. Use repeated seeds to quantify training variability. Inference across plants requires independent testbeds. The main mechanism comparison uses the directional difference in forecasting loss and AUPRC between response-matched and target-only centers. Also report accepted-match coverage, profile distances, and normal forecast errors on accepted and rejected regimes. These diagnostics distinguish a mismatch in borrowed dynamics from a calibration problem that arises after scoring.

\section{Discussion}

The transfer protocol measures reuse within a shared physical loop. A plant-wide abnormal event can affect equipment outside that loop and may leave the monitored signals nearly unchanged. Report the fraction of the test stream and labeled intervals observable through the selected signals alongside the primary metrics. The evaluation estimates detection performance for the selected signal projection and reports events that fall outside its scoring coverage.

Logged actuation can carry information about recent sensor changes because the controller reacts to the process. Holding later sensor inputs out of the rollout therefore removes direct assimilation, but it does not remove feedback through the action stream. The actuator-free ablation measures the incremental predictive value of the logged actuation. Estimating the effect of an intervention would require further assumptions or controlled evidence. The method is designed for read-only monitoring, where its outputs are discrepancies and alarms for operator review.

When operating schedules or equipment change, calibration can drift even if the transfer model remains useful. The normal-block false-alarm rate and data-coverage fraction must be interpreted jointly. A monitor that abstains during common operating periods can show few false alarms while providing limited coverage. Normal histories are also only as representative as their collection periods. Assessing performance at another site requires normal data that cover that site's operating regimes.

\section{Conclusion}

We propose a latent world model that uses recorded actuation to forecast normal sensor responses and transfers local dynamics between comparable industrial process regimes. The method uses medoids to organize normal histories, matches regimes using observed response profiles, and detects deviations through calibrated forecast surprise. The scalar analysis gives a precise condition for beneficial parameter shrinkage under its assumptions. The bidirectional testbed protocol evaluates whether that mechanism improves process monitoring and separates its contribution from generic pretraining, local scoring, and threshold calibration.

\appendix
\section{Supplementary Bibliographic Notes}

\subsection{3D Vision and Geospatial Analysis}

Monocular image-based retrieval benchmarks and representations include SHREC 2019, holistic generative retrieval, reinforcement learning for view selection, recurrent multimodal fusion, and knowledge graphs for cross-domain shape retrieval~\cite{li2019shrec,nie2019hganverified,nie2019characteristic,liang2020lstm3d,chang2024shapekg}.

Point-cloud work covers probabilistic registration of partial observations, geometry-aware cross-attention, and zero-shot registration~\cite{mei2023udpreg,wang2025fully3dv,wang2023zeroreg}. Masked self-supervision and prior-guided completion address representation learning from incomplete inputs~\cite{ren2024pointcmae,gao2025pointpcjournal}. Other work examines restoration and robustness in multiview reconstruction~\cite{liu2026realx3d,wang2026poinitcvpr}.

Generative 3D work includes text-guided generation, personalized UV maps, controllable object placement, and text-guided insertion into 3D scenes~\cite{10684147,wang2024uvmap,rigo2026pocidiffverified,li2025freeinsertacm}. Further applications include multiview motion for sign language production, spectral image fusion, and agents for geospatial vision~\cite{muk2026mvsign,wang2024ssdag,chen2025geoagent}.

\subsection{Biomedical Imaging and Visual Question Answering}

Structure-sensitive segmentation has been studied for retinal vessels, histopathology regions, and polyps~\cite{wang2025hmmamba,wang2024uhrmlp,wang2025mbtpolyp}. Imaging studies also address deformable registration with learned representations, label-free selection of registration settings, and medical image generation under class imbalance~\cite{ma2023rfrwwanetverified,ma2024llmmorph,li2026contrastive,nie2025causalmed}.

Medical visual question answering has motivated studies of causal structures and risk-aware question selection~\cite{xu2025scmllm,zhu2026ask4vg}. The physiological simulation studies discussed in Section~\ref{sec:related} use temporal modeling in a distinct measurement setting.

\subsection{Model Adaptation, Robustness, and Efficiency}

Related machine learning topics include adapting semantic segmentation at test time and preserving zero-shot robustness in vision-language models~\cite{wang2023diga,xing2026finetunefindings}. Studies of affect and facial imagery address ambiguous expression labels, emotion in dialogue, and robustness of deepfake detection~\cite{wang2022ferverified,nie2026dialogue,wang2023turn}. Deep trajectory supervision and fine-grained expert pruning concern network training and inference efficiency, respectively~\cite{wang2026deeptrajectory,liu2026moepruning}.

\nocite{kheddar2023dtl,gauthama2021icsml,zhao2019unknownattack}
\nocite{pearson1901pca,jolliffe2002pca,mushtaq2018pam}
\nocite{bendavid2010domain,pan2009tca,chen2023crossdomain}

\clearpage
\bibliographystyle{plain}
\bibliography{sample,world_models,scholar_profile}
\end{document}